\documentclass{article}
\usepackage{spconf,amsmath}

\usepackage{enumitem}
\setlist{nosep, leftmargin=14pt}
\usepackage{booktabs}
\usepackage{mwe} % to get dummy images
\usepackage{amssymb}
\usepackage{graphicx}
\usepackage{multirow}
\usepackage{siunitx}
\usepackage{url}
\usepackage{cite}
\usepackage[font=small,labelfont=bf]{caption}
\usepackage{xcolor}

\newcommand{\sd}[1]{{\small$\pm$#1}}

\input{v4_numbers}

\title{Learning Priors for Data-Efficient Low-Count PET Reconstruction}

\name{
Jeremiah Fadugba$^{\star}$ \quad 
Jonathan Shock$^{\star}$  \quad 
James Keaveney$^{\dagger\ddagger}$ \quad 
}
\address{$^{\star}$ Department of Mathematics and Applied Mathematics, University of Cape Town, South Africa \\
$^{\dagger}$ School of Physics, University College Dublin, Ireland\\
$^{\ddagger}$ Department of Physics, University of Cape Town, South Africa\\
}

\begin{document}
\ninept
\maketitle

\begin{abstract}

Expanding access to PET imaging in resource-constrained settings has motivated cost-effective scanner designs. However, these scanners may have lower sensitivity, producing low-count measurements with low signal-to-noise ratios that complicate reconstruction.
Deep-unrolled reconstruction methods combine explicit PET acquisition physics with learned image priors and have improved reconstruction from low-count measurements.
However, the influence of the learned prior on reconstruction performance, particularly at lower counts, remains poorly understood.
We examine what a learned prior adds across count levels, its training-data requirements, and the effect of its architecture. Within a fixed deep-unrolled network, we compare three single-scale and two multi-scale priors across five simulated count levels, reducing the number of training slices to assess data efficiency.
All learned priors improved structural similarity index measure (SSIM), peak signal-to-noise ratio (PSNR), and background noise at every count level. Lesion contrast improved at the two highest count levels and, for all priors except RSTR, at the third. At the two lowest, untuned OSEM had higher contrast but 2.1 to 3.4 times the background noise.
With 25\% of the training data at three count levels, both multi-scale priors lost 0.004--0.010 SSIM, compared with at most 0.002 for single-scale priors. In simulation, resampling Poisson noise from the expected data recovered much of UNet's loss at the lowest count level, while the tested thinning scheme, which requires no expected data, gave no gain.
Learned priors outperformed tuned OSEM at all three tuned count levels, and UNet reached higher SSIM in less GPU time with one to four unrolled iterations, depending on count level.

\end{abstract}

\section{Introduction}
\label{sec:intro}

\begin{table*}[t]

\centering\small\setlength{\tabcolsep}{1.5pt}
\caption{Test results, mean$\pm$SD over 3 training seeds. SSIM over the whole image; PSNR (dB) inside the head; CRC and background noise read together. $^\dagger$OSEM with its iteration count and Gaussian post-filter chosen on the validation split, separately for SSIM and PSNR; CRC and noise at the SSIM setting. Bold: best per column (tuned OSEM excluded).}
\label{tab:main}
% Generated by python -m paper.make_isbi_v4.
\begin{tabular}{llcccccccc}
\toprule
 & & \multicolumn{4}{c}{BrainWeb L0 (5.3M counts)} & \multicolumn{4}{c}{BrainWeb L4 (30k counts)} \\
\cmidrule(lr){3-6}\cmidrule(lr){7-10}
Method & Params & SSIM$\uparrow$ & PSNR$\uparrow$ & CRC$\uparrow$ & Noise$\downarrow$ & SSIM$\uparrow$ & PSNR$\uparrow$ & CRC$\uparrow$ & Noise$\downarrow$ \\
\midrule
OSEM (8$\times$6) & -- & .886 & 19.02 & .662 & .372 & .625 & 5.80 & \textbf{.590} & 1.654 \\
OSEM, tuned$^\dagger$ & -- & .888 & 19.15 & .688 & .367 & .760 & 15.65 & .374 & .559 \\
MLEM (8 it) & -- & .803 & 16.68 & .321 & .474 & .738 & 14.33 & .323 & .618 \\
\midrule
\multicolumn{10}{l}{\textit{Fixed training noise (standard protocol)}} \\
ResUnit (FBSEM) & 28.6k & .927\sd{.001} & 20.66\sd{0.04} & .814\sd{.013} & .314\sd{.001} & .795\sd{.001} & 16.28\sd{0.02} & .381\sd{.006} & .504\sd{.001} \\
RSTR (TransEM) & 77.4k & .925\sd{.001} & 20.60\sd{0.01} & .794\sd{.005} & .317\sd{.000} & .777\sd{.002} & 16.17\sd{0.01} & .386\sd{.016} & .511\sd{.000} \\
LiSeR & 4.8k & .927\sd{.002} & 20.66\sd{0.03} & .829\sd{.003} & .314\sd{.001} & .792\sd{.001} & 16.24\sd{0.01} & .381\sd{.006} & .505\sd{.001} \\
SepUNet & 16.6k & .927\sd{.002} & 20.80\sd{0.07} & .830\sd{.001} & .309\sd{.002} & .798\sd{.001} & 16.42\sd{0.01} & .411\sd{.007} & .495\sd{.001} \\
UNet & 118.3k & .933\sd{.001} & 20.96\sd{0.08} & .832\sd{.006} & .304\sd{.003} & .805\sd{.003} & 16.52\sd{0.02} & .425\sd{.007} & .489\sd{.001} \\
\midrule
\multicolumn{10}{l}{\textit{Poisson noise resampled every training step}} \\
ResUnit & 28.6k & .927\sd{.001} & 20.67\sd{0.02} & .814\sd{.006} & .314\sd{.001} & .796\sd{.001} & 16.29\sd{0.02} & .387\sd{.003} & .504\sd{.002} \\
RSTR & 77.4k & .924\sd{.001} & 20.59\sd{0.02} & .786\sd{.016} & .317\sd{.001} & .778\sd{.002} & 16.18\sd{0.01} & .384\sd{.011} & .511\sd{.001} \\
LiSeR & 4.8k & .927\sd{.002} & 20.63\sd{0.05} & .824\sd{.007} & .316\sd{.002} & .792\sd{.001} & 16.23\sd{0.01} & .380\sd{.004} & .505\sd{.000} \\
SepUNet & 16.6k & .930\sd{.001} & 20.92\sd{0.04} & .842\sd{.005} & .305\sd{.001} & .801\sd{.002} & 16.49\sd{0.00} & .428\sd{.008} & .492\sd{.000} \\
UNet & 118.3k & \textbf{.936}\sd{.000} & \textbf{21.13}\sd{0.01} & \textbf{.861}\sd{.008} & \textbf{.298}\sd{.001} & \textbf{.812}\sd{.002} & \textbf{16.63}\sd{0.03} & .457\sd{.015} & \textbf{.484}\sd{.001} \\
\bottomrule
\end{tabular}
\end{table*}

Positron emission tomography (PET) provides quantitative information about physiological and molecular processes of the body and is widely used in oncology, neurology, and cardiovascular imaging. 
The measured coincidence events are affected by Poisson noise as well as attenuation, normalization, scatter, random coincidences, and the spatial characteristics of the imaging system. These challenges become increasingly important as the number of acquired counts decreases~\cite{8581448}.

\begin{figure}[t]

    \centering
    \includegraphics[width=\columnwidth]{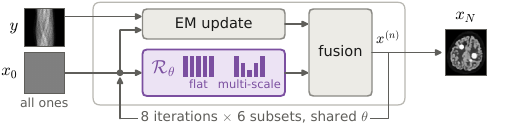}
    \caption{Unrolled forward--backward-splitting EM network. Each step combines an EM update with the learned prior $R_\theta$. Physics, fusion and training are fixed; only $R_\theta$ changes: single-scale (flat) or multi-scale. Bars: image resolution at each stage of $R_\theta$.}
    \label{fig:pipeline}
\end{figure}

% Classical and background problem
PET image reconstruction has conventionally used statistical iterative algorithms such as maximum-likelihood expectation-maximization (MLEM)~\cite{shepp1982} and ordered-subsets expectation-maxi\-mi\-zation (OSEM)~\cite{hudson1994accelerated}. Though these algorithms explicitly model PET acquisition physics, repeated iterations amplify noise, generally requiring early stopping or explicit regularization~\cite{Qi_2006}. This is particularly relevant in resource-constrained settings, where lower-cost scanners may have reduced detection sensitivity and therefore yield lower-count measurements~\cite{catana2019development}.

% Related works
Deep learning provides several approaches to PET reconstruction. Direct networks such as DeepPET~\cite{haggstrom2019deeppet} learn the mapping from projection data to images, potentially requiring substantial training data. Unrolled methods incorporate the PET forward model into reconstruction stages combining model-based updates with learned image-domain operators. This reduces what must be learned and may improve data efficiency. FBSEM-Net \cite{mehranian2021model, cordadincan2022memory} integrates a convolutional neural network (CNN) into forward-backward splitting expectation-maximization, while TransEM~\cite{hu2022transem} uses a residual Swin-Transformer block as the learned operator.

In these unrolled methods, the learned prior is an image-domain regularization operator implemented using a neural network. It transforms the current image estimate to suppress noise and preserve image structure, complementing the measurement-driven EM update. Here, “learned prior” refers to the complete regularization operator, while “network” refers to its trainable component. 
We investigate what a learned prior contributes relative to tuned OSEM across count levels and at what computational cost, how its performance depends on the amount of training data, and how its architecture affects these outcomes. We compare five architectures with the PET forward model, EM updates, fusion rule, unrolling depth, and training protocol fixed in the main comparison. Reduced cost is represented only by reduced counts on one simulated scanner.

\section{Background and Methods}
\label{sec:methods}

\subsection{Deep Unrolled PET reconstruction}

Let \(x\in\mathbb{R}_{+}^{N}\) denote the unknown activity image and \(y\in\mathbb{N}_{0}^{M}\) the measured projection data, where \(N\) is the number of image voxels and \(M\) is the number of measurement bins. We use \(i\) to index measurement bins and \(j\) and \(k\) to index image voxels. The system matrix \(H=[h_{ij}]\in\mathbb{R}_{+}^{M\times N}\) describes the PET forward model, and \(b_i\) denotes the expected additive contribution from scatter and random coincidences in bin \(i\). Measurements are modeled as
\[
y_i\sim\operatorname{Poisson}\!\left(
\sum_{k=1}^{N}h_{ik}x_k+b_i
\right).
\tag{1}
\]
Reconstruction uses ordered subsets. For a subset \(\mathcal{S}\) of bins, voxel \(j\) has sensitivity \(s_j=\sum_{i\in\mathcal{S}}h_{ij}\). Given image estimate \(x^{(n)}\) at update \(n\), the EM estimate is
\[
x_{\mathrm{EM},j}^{(n+1)}
=
\frac{x_j^{(n)}}{s_j}
\sum_{i\in\mathcal{S}}
h_{ij}
\frac{y_i}{
\sum_{k=1}^{N}h_{ik}x_k^{(n)}+b_i
}.
\tag{2}
\]
We denote the learned image-domain regularization operator by \(R_\theta\), where \(\theta\) contains its trainable parameters. It has the residual form
\[
R_\theta(z)=\bigl[z+f_\theta(z)\bigr]_+,
\]

where \(z\) is the input image, \(f_\theta\) is the trainable neural network predicting an image correction, and \([\cdot]_+\) applies element-wise non-negativity (RSTR has no such clamp). At each update, the learned prior \(R_\theta\) is applied to the current estimate,
\[
x_{\mathrm{reg}}^{(n+1)} = R_\theta\!\left(x^{(n)}\right),
\tag{3}
\]
so that the EM estimate~(2) and the regularized image~(3) are both computed
from the same \(x^{(n)}\). They are fused element-wise,
\[
x^{(n+1)}=\frac{2\,x_{\mathrm{EM}}^{(n+1)}}{t+\sqrt{t^2+4gS\,x_{\mathrm{EM}}^{(n+1)}}},\quad t=1-gS\,x_{\mathrm{reg}}^{(n+1)},
\tag{4}
\]
where \(g\) is a learned scalar and \(S\) the inverse subset sensitivity. The EM update is not differentiated, and gradients stop between outer iterations. One outer iteration passes over all subsets; the main comparison uses 8 outer iterations of 6 subsets (\(8\times6\)). Learned methods zero the image outside the \(120\times120\) crop after each update, while OSEM reconstructs the full image and is cropped for scoring. Thus, the comparison with OSEM changes more than the prior.
\begin{figure*}[t]
    \centering
    \includegraphics[width=\linewidth]{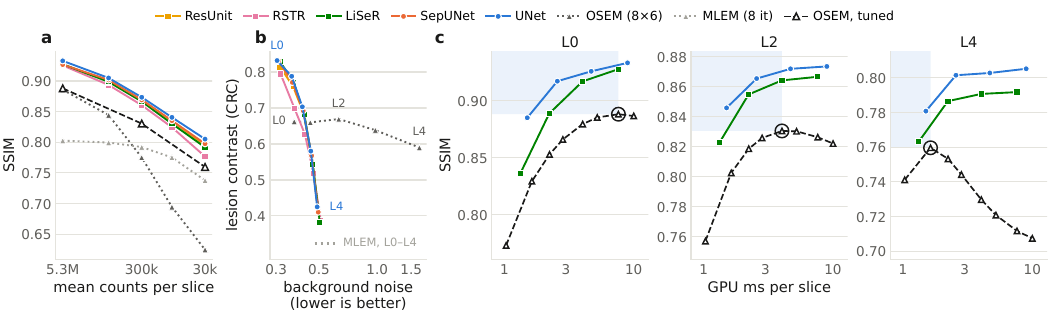}
    \caption{Learned priors across count levels. (a) Test SSIM vs. mean counts per slice. (b) CRC vs. background noise (L0 to L4 trajectories). From L0 to L4, OSEM's noise grows 4-fold; learned priors have lower noise and, at L3 and L4, lower CRC. Circles: multi-scale; squares: single-scale; MLEM: range over L0--L4. (c) SSIM vs. GPU time per slice for UNet and LiSeR trained for $n=1,2,4,8$ outer iterations, and OSEM($k\times6$) with its tuned post-filter (triangles; ring: validation-best $k$; shaded: faster and higher SSIM than the ring; times with a 4\,mm filter).}
    \label{fig:counts}
\end{figure*}
\subsection{Learned Prior}
\label{sec:reg}

We group the five priors we study into two classes according to the scale at which $f_\theta$ operates.

\textbf{Single-scale priors} operate only at the reconstruction resolution, so their receptive field grows with depth (LiSeR's spatial GroupNorm also carries spatial information). We consider three: the FBSEM residual unit (ResUnit)~\cite{mehranian2021model}, the TransEM residual Swin-Transformer (RSTR)~\cite{hu2022transem}, and LiSeR, which we introduce as a lightweight residual block using depthwise-separable convolutions~\cite{chollet2017}. ResUnit and LiSeR have depth 5 and width 32; RSTR has dimension 96, one block, 12 heads and window size 4.

\textbf{Multi-scale priors} process the image at more than one resolution, which enlarges the receptive field without additional depth. We consider two:
a two-level UNet~\cite{Ronneberger2015-xy}, and SepUNet, which we introduce with the same topology as UNet but depthwise-separable convolutions~\cite{chollet2017}. Both have base width 16 and two downsamplings.

To summarize the comparison, we define the \emph{class margin} as the score of the worst multi-scale prior minus the score of the best single-scale prior, with the sign chosen so that higher is better for every metric. A positive margin therefore means that every multi-scale prior outperforms every single-scale prior.

\subsection{Data and Training Details}
\label{sec:data}
\textbf{Data:} We used the 20 subjects of the BrainWeb digital phantom~\cite{collins1998brainweb, aubert2006twenty}, each with five in-plane rotations within $\pm15^\circ$ of the unrotated phantom and 10 axial slices per rotation, giving 1000 slices. We randomly split these into 720 training, 80 validation and 200 test slices. The split is by slice: all 20 subjects appear in all sets, and each test slice has a training slice from the same subject and axial plane at another rotation, with the same lesions. This design was used to investigate reconstruction behavior under a shared, controlled anatomical distribution, rather than generalization to unseen subjects. Each subject volume contains 15 lesions (9 hot, 6 cold) with radii of 8.0--14.5\,mm.
We simulated an mMR-like single-ring geometry~\cite{delso2011mmr} using parallelproj~\cite{schramm2024parallelproj}: a $172\times172$ image with 2.086\,mm voxels cropped to $120\times120$, $173\times252$ sinograms, known attenuation factors $A$ and normalization factors $\nu$, and no scatter or randoms ($b=0$). 

Levels L0--L4 have mean $5.3\times10^{6}$, $1.0\times10^{6}$, $3.0\times10^{5}$, $1.0\times10^{5}$, and $3.0\times10^{4}$ expected counts per test slice before normalization. Reconstruction uses a 1.5\,mm blur, so the learned prior can compensate for a forward-model mismatch; OSEM is reconstructed with the same mismatch.

\textbf{Training:} All models used the same protocol, without hyperparameter tuning per architecture: Adam with initial learning rate \(10^{-3}\), a plateau-based learning-rate scheduler, batch size 15, and up to 120 epochs. We minimized foreground-weighted mean squared error between the final reconstruction and ground-truth activity image, weighting pixels with target above 5\% of the batch maximum by 10. Each architecture–count-level pair used three independent random seeds.

\textbf{Training-set size:} We trained on 25\%, 50\%, and 75\% subsets of the 720 training slices, for up to 480, 240 and 160 epochs, so that the maximum number of gradient steps is equal, with early stopping and scheduler patience scaled to match. 

\textbf{Poisson resampling:} at every step, we redrew the sinogram from expected data $\bar y$, available only in simulation, changing only the noise realization (all priors at L0/L4; UNet, LiSeR also at L4 with 25\% data). We tested binomial thinning to 50--100\% of the counts, rescaled to the original mean, which requires no expected data but increases training noise, for UNet and LiSeR at L0, L4, and L4 with 25\% data.

\textbf{Evaluation:} On the 200 test slices we report SSIM over the whole $120\times120$ image, PSNR inside the head, lesion contrast recovery coefficient (CRC), and background noise. CRC uses the 190 test slices with lesions, comparing lesion and background contrast, with the background from a three-pixel ring around each lesion, or the whole lesion-free foreground if the ring is too small. Background noise is the SD of reconstruction error divided by mean true activity, both over lesion-free foreground. It therefore includes noise, blur and spatially varying bias, but excludes a uniform offset and does not measure variation across repeated scans. We interpret CRC with background noise, as noise alone can increase CRC. We bootstrap 95\% CIs over test slices treated as independent, drawing one training seed per model to include seed variability.

\textbf{Tuned OSEM:} Besides standard OSEM(8$\times$6), we report OSEM with two parameters tuned: iteration count $k\in\{1,2,3,4,\allowbreak 6,8,12,16\}$ (6 subsets throughout) and in-plane Gaussian post-filter FWHM $\{0,2,4,6,8,10\}$\,mm (voxel size 2.09\,mm; 0 = no filter). At each count level, we selected the setting with the highest mean on the 80 validation slices, separately for SSIM and PSNR, then scored it once on the test split. Tuning was performed at L0, L2 and L4, selecting $12\times6\;(2\,\mathrm{mm})$ at L0, $6\times6\;(4\,\mathrm{mm})$ at L2, and $2\times6\;(4\,\mathrm{mm})$ (SSIM) at L4.

All models were trained and evaluated on an NVIDIA L40S GPU. Timings use batches of 15 with data already on the GPU, excluding loading; OSEM was timed with a 4\,mm filter at every level, although the tuned setting at L0 uses 2\,mm.

\section{Results}

\subsection{Reconstruction Performance}
Every learned prior exceeded standard OSEM(8$\times$6) in SSIM and PSNR at every count level (Table~\ref{tab:main}, Fig.~\ref{fig:counts}a).
The SSIM gain over OSEM grew from \V{gain.L0.ssim} at L0 to \V{gain.L4.ssim} at L4, where OSEM fell to \V{osem.L4.ssim} and the learned priors stayed at \V{learned.L4.ssim}; the PSNR gain grew from \V{gain.L0.psnr} to \V{gain.L4.psnr}\,dB. 

Against tuned OSEM, the advantage does not grow as counts fall. The SSIM gain was 0.037--0.045 at L0, 0.030--0.043 at L2 and 0.017--0.046 at L4, and the PSNR gain shrank from 1.4--1.8\,dB at L0 to 0.6--0.9 and 0.5--0.9\,dB at L2 and L4. The growth in gain against the standard OSEM(8$\times$6) is therefore a property of the unfiltered baseline, and a tuned baseline removes most of it.

With full training data, the whole-image SSIM class margin ranged from $-0.001$ to $+0.002$, with slice-level bootstrap CIs including zero at all five levels. Multi-scale priors however gave consistently higher PSNR by 0.06--0.14\,dB and lower background noise by 0.003--0.009, with slice-level bootstrap CIs excluding zero at all five levels. These advantages were small.

Contrast and noise differ across count levels (Fig.~\ref{fig:counts}b). At L0, learned priors have higher CRC (\V{learned.L0.crc} vs \V{osem.L0.crc}) and lower noise (\V{learned.L0.bg_noise} vs \V{osem.L0.bg_noise}) than OSEM. All five priors have lower CRC than untuned OSEM at L3 and L4, and RSTR also does at L2 (0.627 vs 0.669). At L4, OSEM has the highest CRC in Table~\ref{tab:main}, with noise \V{osem.L4.bg_noise}. Learned priors reduce noise to \V{learned.L4.bg_noise} at lower CRC (\V{learned.L4.crc}). Tuned OSEM uses a post-filter (L4: CRC \V{e13.L4.osemtuned.crc}, noise \V{e13.L4.osemtuned.bg_noise}), but every learned prior has higher CRC and lower noise than tuned OSEM at L0, L2 and L4.

With fewer outer iterations, the SSIM gain need not increase GPU time (Fig.~\ref{fig:counts}c). UNet exceeded validation-tuned OSEM in SSIM with less time at $n=2,4$ for L0, $n=1,2$ for L2 and $n=1$ for L4; at $n=1$ for L0 the difference was \V{e13.L0.unet.n1.ssim__full.vstuned.ci}. Eight-iteration UNet took 8.97\,ms per slice, against tuned OSEM's 7.62, 4.03 and 1.63\,ms at L0, L2 and L4. At L4, one iteration gave +0.021 SSIM in 1.50\,ms per slice versus 1.63\,ms for OSEM. At L0, two iterations (2.57\,ms) gave +0.029 SSIM in a third of OSEM's measured 7.62\,ms with a 4\,mm filter. At L0, LiSeR gave a clear gain at $n=4$ (\V{e13.L0.liser.n4.ssim__full.vstuned.ci}) but not at $n=2$ (\V{e13.L0.liser.n2.ssim__full.vstuned.ci}). At L4, one-iteration LiSeR gave +0.004 SSIM with CRC $-0.064$ vs.\ tuned OSEM.
Networks trained for 8 iterations but stopped after one lost 0.081--0.132 SSIM relative to networks trained for one when loss was applied only to the final output. Applying loss at every iteration reduced this to 0.006--0.019 for UNet and 0.035--0.054 for LiSeR at L0 and L4.

\subsection{Data efficiency of the learned priors}

\begin{figure}[t]
    \centering
    \includegraphics[width=\columnwidth]{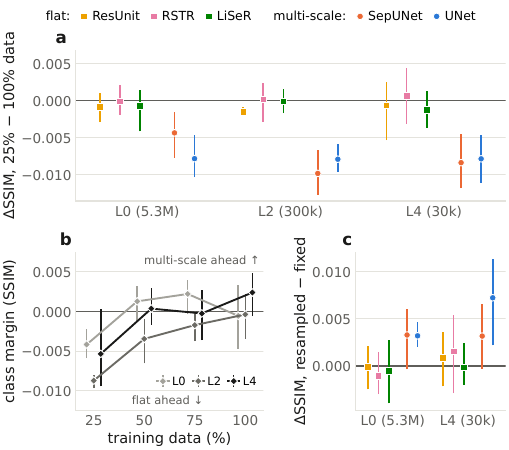}
    \caption{Data Efficiency. (a) SSIM change with 25\% instead of 100\% of the slices. (b) Class margin (worst multi-scale $-$ best single-scale SSIM) against training-set size; a margin below zero means only that the best single-scale prior exceeds the worst multi-scale prior. (c) SSIM change from resampling Poisson noise every step, full data. 95\% CIs over slices and seeds. Flat: single-scale.}
    \label{fig:budget}
\end{figure}
We reduced training-set size while keeping the maximum number of gradient steps constant (Fig.~\ref{fig:budget}a). With 25\% rather than 100\% of training slices, single-scale priors lost at most 0.002 SSIM across evaluated count levels (ResUnit: 0.0015; RSTR: 0.0001; LiSeR: 0.0013), mostly within training-seed variability. Multi-scale priors were more sensitive: SepUNet lost 0.004–0.010 SSIM, and UNet approximately 0.008 at L0, L2 and L4. Parameter count alone did not explain this: at L2, SepUNet (16.6k parameters) lost 0.010 SSIM, while the larger ResUnit (28.6k) lost 0.0015.

Poisson-noise resampling helped with limited training data. At L4 with 25\% data, drawing fresh noise at each training step changed UNet SSIM by \V{e3.unet.gain25.ci}, bringing it close to fixed-noise UNet trained on all 720 slices (difference: \V{e3.unet.r25_vs_f100.ci}). With full training data, resampling improved UNet SSIM by \V{e3.unet.gain100.ci} (Fig.~\ref{fig:budget}c). The tested thinning scheme gave no SSIM gain for UNet or LiSeR in the three simulated conditions. At L4 with 25\% data, UNet SSIM changed by \V{e10.L4.f25.unet.ssim__full.fixed.ci} against fixed noise. These results suggest that noise diversity can reduce the loss from fewer training slices, but we tested no measured data.

\begin{figure}[t]
    \centering
    \includegraphics[width=\linewidth,trim=13.5 0 15 0,clip]{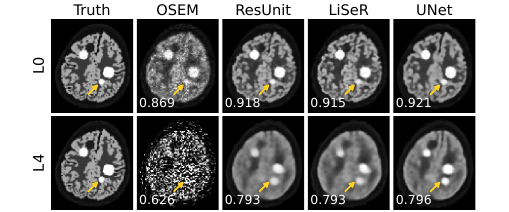}
    \caption{One test slice at L0 and L4 (fixed-noise training, seed 1), one grey scale per row; numbers: SSIM of this slice; arrow: the smallest lesion; OSEM: 8 iterations $\times$ 6 subsets. As counts fall, the learned priors lose lesion contrast and blur the lesions, though all three remain visible; the priors are hard to tell apart by eye.}
    \label{fig:qualitative}  
\end{figure}

\section{DISCUSSION AND CONCLUSION}
\label{sec:disc}

Compared with validation-tuned OSEM, all learned priors improved SSIM by 0.017–0.046, PSNR by 0.5–1.8\,dB, and reduced background noise at L0, L2 and L4. Untuned OSEM had higher CRC at L3 and L4, but 2.1--2.2 and 3.2--3.4 times the noise; tuned OSEM had lower CRC than every learned prior (L4: \V{e13.L4.osemtuned.crc} vs \V{learned.L4.crc}). With few iterations, UNet exceeded tuned OSEM in SSIM with less GPU time. With full training data, multi-scale priors gave small gains (0.06–0.14\,dB PSNR; 0.003–0.009 background noise), difficult to see in the slice shown (Fig.~\ref{fig:qualitative}).

Data efficiency varied by prior class, and parameter count alone does not explain the ordering. At L0, L2 and L4 with 25\% training data, multi-scale priors lost 0.004–0.010 SSIM, compared with $\le 0.002$ for single-scale priors. In simulation, Poisson-noise resampling largely reduced UNet's performance loss at L4; thinning did not.

\textbf{Limitations.} We used only simulated 2-D BrainWeb data (no scatter/randoms, single scanner, no low-cost detector modeled), without clinical task testing. As the split is by slice, the data-efficiency result concerns fewer slices from the same anatomies, not generalization to unseen subjects. The CIs assume independent slices, although the 200 test slices come from 20 subjects and repeat some axial planes. Future work must validate on measured 3-D data.

\section{Compliance with ethical standards}
\label{sec:ethics}
This study used the simulated BrainWeb digital phantoms, for which no ethical approval was required. 

\section{Acknowledgments}
\label{sec:acknowledgments}
This study was supported by the Windfall Foundation and by a New Frontiers Research Award from the Oppenheimer Memorial Trust. The authors have no relevant financial or non-financial interests to disclose. We used Claude Opus 5.5 (Anthropic) to assist with developing the code for data analysis and generating the figures (Figs.~\mbox{1--4}). We used Claude Opus 5.5 and GPT-6.1 Sol (OpenAI) to check statements in the paper against the code and stored results, and ChatGPT (OpenAI) to edit the text. We reviewed, tested, and verified all AI-assisted content. Computations were performed using facilities provided by the University of Cape Town’s ICTS High Performance Computing team: \url{https://hpc.uct.ac.za}

\bibliographystyle{IEEEbib}
\bibliography{strings,refs}

\end{document}